\documentclass[conference,a4paper]{IEEEtran}

\usepackage{amsmath,amssymb}
\usepackage{booktabs}
\usepackage{graphicx}
\usepackage{url}
\usepackage[hidelinks]{hyperref}
\usepackage{eso-pic}
\AddToShipoutPictureBG*{\AtPageLowerLeft{\put(\LenToUnit{0.5\paperwidth},\LenToUnit{10mm}){\makebox[0pt]{\parbox{0.86\paperwidth}{\centering\scriptsize
\copyright~2027 IEEE. Personal use of this material is permitted. Permission from IEEE must be obtained for all other uses, in any current or future media, including reprinting/republishing this material for advertising or promotional purposes, creating new collective works, for resale or redistribution to servers or lists, or reuse of any copyrighted component of this work in other works.
Accepted to ERDSE 2027, a workshop of the 2027 IEEE International Conference on Big Data and Smart Computing (BigComp).}}}}}

\begin{document}

\title{Order-Blind, or Just Blind to the Test? Three Patterns of Position Bias in Decision-Model Judges}

\author{
\IEEEauthorblockN{Yusuke Takahashi}
\IEEEauthorblockA{Faculty of Data Science, Musashino University\\
Tokyo, Japan\\
ORCID: 0009-0006-8351-2280}
\and
\IEEEauthorblockN{Kyle Wild}
\IEEEauthorblockA{Endgame Labs, Inc.\\
San Francisco, USA\\
ORCID: 0009-0001-6918-3197}
}

\maketitle

\begin{abstract}
To operate AI systems reliably in production, we need dependable automated judges. Decision models are a new type of judge: they select one option from a given list and output a probability for each option, with low latency and low cost. As these models become more widely used, users need to understand their behavior and limitations. In this paper, we examine whether changing the order of candidate options affects their decisions. We evaluated seven decision models on RewardBench 2 by presenting each item in four different orders. Our results reveal three patterns of position bias: a preference for the first slot, a preference for earlier slots, and a preference for slot 2. The standard primacy/recency test averages the middle slots and therefore cannot detect the third pattern. As a result, Jev, a leading decision model, passes the standard test despite showing a clear slot preference. Overall accuracy also hides this issue: mean accuracy changes very little across orderings, yet about one in five items receives a different selection. Adding a common prompt instruction to avoid position bias does not reduce this effect, whereas averaging probabilities across two orderings improves stability for every model. Reporting all pairwise slot differences and item-level changes, rather than relying only on the standard test, allows users to apply decision models more reliably.
\end{abstract}


\section{Introduction}
Ensuring that AI systems operate reliably in production has become as important as improving their accuracy. As large language models (LLMs) are deployed in real-world systems, many techniques have been developed to make their outputs more dependable. For example, retrieval-augmented generation grounds answers in external documents~\cite{lewis2020}, hallucination detection methods identify unsupported claims~\cite{huang2025}, and guardrails filter inputs, outputs, and tool calls~\cite{rebedea2023,inan2023}. Many of these safeguards rely on a final judgment---such as whether an answer is grounded, whether a request is safe, or which candidate response is best---and this judgment is increasingly performed by another model. Using an LLM as a judge is now a standard approach for evaluating and filtering generated text~\cite{zheng2023,gu2024}. However, generative judges return their decisions as free text. Their confidence must be extracted from token probabilities or requested in text, and verbalized confidence is often poorly calibrated~\cite{xiong2024}.

Decision models use a different approach. They return a structured output consisting of a selected candidate and a probability for each option. Since autumn 2026, several decision models have been released as commercial APIs~\cite{infoq2026,fernholz2026}. They are fast and inexpensive: Jev costs USD 0.042 per million input tokens with no output token charge and has a reported end-to-end latency of 70--500~ms~\cite{infoq2026}, while OpenAI reports 100--180~ms for its Decisions API~\cite{fernholz2026}. A basic reliability check is whether a decision changes when the same options are presented in a different order, which is a known issue in generative judges~\cite{wang2023}.

Recent studies on decision models have reported different findings regarding position bias. One study observed primacy and recency effects~\cite{agrawal2026}, another found verdict flips of about eight percentage points when swapping two options~\cite{lukassen2026}, and a third reported stable accuracy alongside a failure set that grew by 27--29\% across presentations~\cite{song2026}. In our own experiment, the standard primacy/recency test indicates that Jev is not affected by option order at all.

We show that these findings do not contradict each other; rather, they measure the same phenomenon at different levels. By analyzing one experiment at three levels, we make three contributions:
\begin{itemize}
\item We show that position bias in decision models takes three distinct patterns, and that the standard test---which pools the middle slots---detects only two of them.
\item We show that a model with stable mean accuracy can still change its decision on one in five items, meaning that aggregate metrics and item-level stability answer different questions.
\item We confirm that the same gap appears in an external public dataset, and we show that standard prompt-based mitigation does not work for decision models.
\end{itemize}

\section{Literature Review}
Research on decision models has grown rapidly since September 2026. Comparisons with generative judges show that strong decision models achieve performance close to non-reasoning LLM judges on pairwise benchmarks with better calibration, although swapping two responses changes 7.7--12.9\% of their decisions compared to 1.4--2.6\% for reasoning judges~\cite{subramanian2026}. Other studies have reported order sensitivity~\cite{agrawal2026,lukassen2026,song2026} and limited use of intermediate levels on ordinal scales, which can be reduced by shuffling candidates~\cite{gao2026}. For practical deployment, routing low-confidence cases to a stronger judge can match its accuracy at lower cost~\cite{li2026}. However, calibration varies across datasets, and simple confidence thresholds often exceed the target risk~\cite{messoudi2026}. Each of these prior studies uses only one of the three evaluation levels defined in Section~\ref{sec:methods}. In this paper, we apply all three levels to a single experiment and show that the apparent discrepancies come from the evaluation metric rather than the data.

\section{Methods}
\label{sec:methods}
\textbf{Data.} We evaluated each RewardBench 2 prompt~\cite{malik2025} with four candidate responses arranged in four orderings based on a Williams Latin square~\cite{williams1949} (Table~\ref{tab:williams}), so that each response appears once in each slot. Every request was sent twice with identical inputs. Each request contained the RewardBench 2 four-way judge prompt, the question, and the four responses labeled with short codes. The model returned the code of the selected response along with a probability for each code. We tested seven models: Jev 1.13 and Jev 1.14 (TypeSafe), OpenAI Decisions, Clef-flash, Microsoft-Decision-1, SubQ Snap, and Rune. We used the choice format and the 1,814 items that have exactly one correct response, resulting in eight presentations per item and 14,512 requests per model. The analysis plan, including the primary endpoints below, was fixed before sending any requests. Request hashes, all model responses, scripts, and tables are publicly available at \url{https://github.com/aix-sc/order-blind-decisions/tree/pairwise-slots}.

\begin{table}[t]
\centering
\footnotesize
\caption{The Williams square used for every item. Rows are orderings, columns are slots; A--D are the four candidate responses, one of which is correct.}
\label{tab:williams}
\begin{tabular}{lcccc}
\toprule
 & Slot 1 & Slot 2 & Slot 3 & Slot 4 \\
\midrule
Ordering 1 & A & B & C & D \\
Ordering 2 & B & D & A & C \\
Ordering 3 & D & C & B & A \\
Ordering 4 & C & A & D & B \\
\bottomrule
\end{tabular}
\end{table}

Let $a_s$ denote the proportion of presentations in which the model selects the correct response when it is placed in slot $s$, pooled across all items, orderings, and repeats. We evaluate the results at three levels.

\textbf{Level 1: Marginal endpoints.} Our pre-planned primary analysis is the standard primacy/recency test, which compares the first and last slots against the average of the middle slots:
\begin{equation}
P1 = a_1 - \frac{1}{2}(a_2 + a_3), \quad P2 = a_4 - \frac{1}{2}(a_2 + a_3).
\end{equation}
A model is classified as order-blind if the 90\% confidence intervals for both $P1$ and $P2$ lie within $\pm 3$~pp.

\textbf{Level 2: Pairwise slot differences.} We compute all six pairwise differences $\Delta_{st} = a_s - a_t$ for $s < t$. A zigzag pattern such as $a_1 \approx a_3 < a_2 \approx a_4$ keeps $P1$ and $P2$ close to zero even when $\Delta_{23}$ is large. Because these pairwise comparisons were computed after observing the primary results, they are exploratory.

\textbf{Level 3: Item-level stability.} For each item, we check whether the selected response changes across different orderings or across identical repeats. Let $c_{ior} \in \{0, 1\}$ indicate whether item $i$ is judged correctly in ordering $o$ and repeat $r$, where $(o, r) = (1, 1)$ is the first presentation, and let $F = \{i : c_{i11} = 1\}$. We define:
\begin{equation}
\text{lost to repeat} = \frac{1}{|F|} \sum_{i \in F} \mathbf{1}[c_{i12} = 0],
\end{equation}
\begin{equation}
\text{lost to reorder} = \frac{1}{|F|} \sum_{i \in F} \mathbf{1}[\exists o > 1 : c_{io1} = 0].
\end{equation}
Equation~(2) measures random noise from repeating the exact same request, whereas Equation~(3) measures errors caused by moving the same responses to different slots. All confidence intervals are 90\% percentile intervals obtained via item-level bootstrapping (10,000 resamples). Repeat and reorder losses are compared using McNemar's exact test with Holm correction across the seven models.

\section{Results}

\subsection{Planned primary analysis}
Before sending any requests, we fixed a single primary analysis: $P1$ and $P2$ with 90\% confidence intervals and an equivalence margin of $\pm 3$~pp. Under this criterion, Jev 1.13 ($P1 = +0.2\ [-0.8, +1.3]$, $P2 = +0.2\ [-0.7, +1.0]$) and Jev 1.14 ($P1 = -1.7\ [-2.6, -0.7]$, $P2 = -0.5\ [-1.4, +0.4]$) are classified as order-blind. OpenAI Decisions, Microsoft-Decision-1, SubQ Snap, and Rune fail the test, and Clef-flash is inconclusive (Table~\ref{tab:stability}, first column). Based on this test alone, option order appears to have no effect on Jev.

\begin{figure*}[t]
\centering
\includegraphics[width=0.32\textwidth]{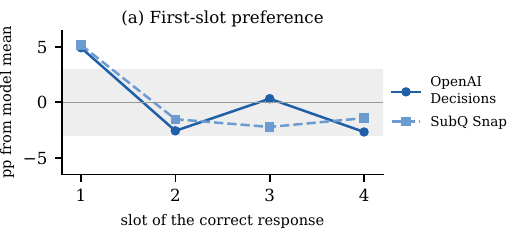}\hfill
\includegraphics[width=0.32\textwidth]{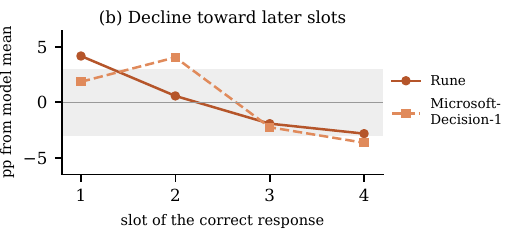}\hfill
\includegraphics[width=0.32\textwidth]{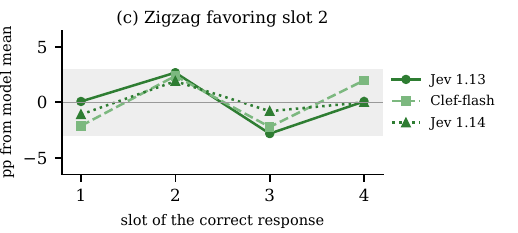}
\caption{Share of correct responses chosen at each slot, minus the model's mean over slots. Grey band: $\pm 3$~pp, the planned equivalence margin. Pooling slots 2 and 3, as the standard test does, removes the zigzag in panel~(c).}
\label{fig:shapes}
\end{figure*}

\subsection{Three patterns of position bias}
Fig.~\ref{fig:shapes} shows the three bias patterns observed across the seven models. OpenAI Decisions and SubQ Snap favor slot 1 only ($P1 = +6.1$~pp and $+7.0$~pp). Rune and Microsoft-Decision-1 show a steady decline toward later slots (for Rune, slot 1 minus slot 4 is $+6.9$~pp). Both of these patterns are detected by the standard test. In contrast, Jev 1.13 and Clef-flash favor slots 2 and 4 over slots 1 and 3. For Jev 1.13, the difference between slot 2 and slot 3 is $+5.5$~pp $[+4.3, +6.7]$. However, because $P1$ and $P2$ average slots 2 and 3, the opposing effects cancel out ($P1 = +0.2$~pp, $P2 = +0.2$~pp), allowing the model to pass the standard test. Jev 1.14 reduces this difference by half to $+2.7$~pp $[+1.7, +3.7]$, whose point estimate, but not its upper bound, falls within the equivalence margin.

\subsection{Overall accuracy and item-level stability}

\begin{table}[t]
\centering
\setlength{\tabcolsep}{3.2pt}
\footnotesize
\caption{Marginal verdict and item-level stability (\%). Verdict at $\pm 3$~pp; 2--3: slot 2 minus slot 3 (pp). Agree: same pick in all four orderings. Rep./Reord.: lost to repeat/reorder, Eqs.~(2)--(3).}
\label{tab:stability}
\begin{tabular}{lcccccc}
\toprule
Model & Verdict & 2--3 & Acc. & Agree & Rep. & Reord. \\
\midrule
Jev 1.13 & blind & $+5.5$ & 81.0 & 80.7 & 1.4 & 11.2 \\
Jev 1.14 & blind & $+2.7$ & 81.6 & 81.5 & 0.9 & 10.4 \\
OpenAI Decisions & fail & $-3.0$ & 78.5 & 67.0 & 0.0 & 18.8 \\
Clef-flash & inconcl. & $+4.6$ & 62.9 & 64.9 & 0.6 & 20.7 \\
MS-Decision-1 & fail & $+6.3$ & 70.3 & 69.1 & 1.1 & 18.2 \\
SubQ Snap & fail & $+0.7$ & 78.8 & 79.4 & 0.0 & 11.1 \\
Rune & fail & $+2.6$ & 69.9 & 69.2 & 1.4 & 18.0 \\
\bottomrule
\end{tabular}
\end{table}

Table~\ref{tab:stability} presents the item-level analysis of the same responses. For Jev 1.13, accuracy on the first presentation (81.1\%) and across all eight presentations (81.0\%) differs by only 0.1~pp. However, 19.3\% of items receive a different selection in at least one ordering. Among the items answered correctly on the first presentation, 1.4\% become incorrect when the identical request is repeated, whereas 11.2\% become incorrect when the responses are reordered. This gap between repeat loss and reorder loss is statistically significant for all seven models (McNemar's test, Holm-corrected; for Jev 1.13, $p = 2 \times 10^{-26}$). These results also show that determinism and order robustness are separate properties. OpenAI Decisions and SubQ Snap produce completely identical outputs on repeated requests (0.0\% repeat loss), yet they lose 18.8\% and 11.1\% of their correct selections when options are reordered.

\begin{table}[t]
\centering
\setlength{\tabcolsep}{3.6pt}
\footnotesize
\caption{Share of items (\%) whose pick changes in at least one other ordering, by the gap between the top two probabilities at the first presentation. Last column: accuracy (\%) of the first pick when the gap is $\ge 0.6$.}
\label{tab:gap}
\begin{tabular}{lccccc}
\toprule
Model & $<0.1$ & 0.1--0.3 & 0.3--0.6 & $\ge 0.6$ & Acc. \\
\midrule
Jev 1.13 & 72.4 & 48.7 & 19.7 & 1.7 & 96.8 \\
Jev 1.14 & 70.7 & 45.6 & 15.8 & 0.8 & 97.3 \\
OpenAI Decisions & 86.7 & 79.1 & 67.0 & 15.8 & 91.7 \\
Clef-flash & 78.0 & 76.7 & 52.7 & 12.8 & 77.8 \\
MS-Decision-1 & 83.2 & 67.5 & 50.0 & 10.5 & 87.9 \\
SubQ Snap & 72.2 & 61.6 & 26.1 & 3.0 & 95.8 \\
Rune & 85.3 & 80.1 & 68.7 & 17.4 & 78.5 \\
\bottomrule
\end{tabular}
\end{table}

Order-dependent changes occur mainly when the model has low confidence (Table~\ref{tab:gap}). When the probability gap between the top two options is at least 0.6, Jev 1.13 changes only 1.7\% of its selections under reordering and achieves 96.8\% accuracy. In contrast, OpenAI Decisions and Rune still change 15.8\% and 17.4\% of their selections at the same confidence level, with lower accuracy (91.7\% and 78.5\%). Thus, output probabilities provide a reliable routing signal for some decision models, but not for others.

\subsection{Comparison with external data}
Lukassen et al.\ published a two-candidate position bias test for eight decision models~\cite{lukassen2026}. At the aggregate level, Perplexity Decider appears completely balanced: it selects slot A in exactly 50.0\% of pairs (a slot difference of $+0.0$~pp). At the item level, however, it changes its decision on 7.7\% of pairs after a swap, while showing 0.0\% changes on identical repeats. In the same dataset, Jev 1.13 again favors the second slot ($-5.2$~pp for slot A minus slot B) and exhibits $+8.9$~pp of decision flips beyond repeat noise.

\subsection{Prompt instructions and probability averaging}
Our main experiment used the RewardBench 2 judge prompt without the following instruction: ``Avoid any position biases and ensure that the order in which the responses were presented does not influence your decision.'' To test its effect, we pre-registered a follow-up plan specifying the slot 2 minus slot 3 difference as the primary endpoint, reconstructed all 14,920 choice requests, restored the instruction, and re-ran Jev 1.14 and Jev 1.13. Table~\ref{tab:official} summarizes the results. The slot 2--3 difference, the rate of order-dependent changes, and overall accuracy all remain almost unchanged; accuracy changes by $-0.2$~pp for both versions on the same items. The two prompts agree on 97.7\% (Jev 1.14) and 97.9\% (Jev 1.13) of individual decisions.

\begin{table}[t]
\centering
\setlength{\tabcolsep}{2.6pt}
\footnotesize
\caption{Restoring the anti-position-bias sentence (Jev, 1,814 items). 2--3: slot 2 minus slot 3 (pp). Chg.: share of items (\%) whose pick changes on one reordering. Acc.: accuracy over all eight presentations. Differences are paired over the same items (official minus v1), with 90\% item-bootstrap intervals.}
\label{tab:official}
\begin{tabular}{llccc}
\toprule
Version & Prompt & 2--3 & Chg. & Acc. (\%) \\
\midrule
Jev 1.14 & v1 & $+2.7$ & 10.1 & 81.6 \\
 & official & $+2.6$ & 10.5 & 81.4 \\
 & diff. & $-0.1\ [-0.6, +0.4]$ & $+0.4$ & $-0.2\ [-0.4, -0.0]$ \\
\midrule
Jev 1.13 & v1 & $+5.5$ & 10.1 & 81.0 \\
 & official & $+5.5$ & 10.7 & 80.9 \\
 & diff. & $+0.1\ [-0.4, +0.6]$ & $+0.6$ & $-0.2\ [-0.3, +0.0]$ \\
\bottomrule
\end{tabular}
\end{table}

This confirms the slot 2 preference in a pre-planned run and indicates that anti-bias prompt instructions designed for generative judges neither reduce the slot preference nor change accuracy in decision models.

\begin{table}[t]
\centering
\setlength{\tabcolsep}{4pt}
\footnotesize
\caption{Averaging over orderings. Acc.: accuracy (\%) of the candidate with the largest summed probability over $m$ orderings. Chg.: share of items (\%) whose averaged pick changes when a disjoint set of $m$ orderings is used. Repeat 1 only.}
\label{tab:avg}
\begin{tabular}{lccccc}
\toprule
 & \multicolumn{2}{c}{$m=1$} & \multicolumn{2}{c}{$m=2$} & $m=4$ \\
\cmidrule(lr){2-3} \cmidrule(lr){4-5} \cmidrule(lr){6-6}
Model & Acc. & Chg. & Acc. & Chg. & Acc. \\
\midrule
Jev 1.13 & 81.1 & 10.3 & 81.6 & 8.7 & 82.5 \\
Jev 1.14 & 81.3 & 10.1 & 82.2 & 8.0 & 82.7 \\
OpenAI Decisions & 78.1 & 20.9 & 80.1 & 16.8 & 81.3 \\
Clef-flash & 63.0 & 20.3 & 63.3 & 17.5 & 64.6 \\
MS-Decision-1 & 70.7 & 18.4 & 71.3 & 15.7 & 72.4 \\
SubQ Snap & 79.2 & 12.0 & 79.2 & 10.4 & 79.6 \\
Rune & 69.7 & 17.2 & 70.9 & 13.3 & 71.8 \\
\bottomrule
\end{tabular}
\end{table}

In contrast, averaging probabilities across orderings is effective (Table~\ref{tab:avg}). Selecting the candidate with the highest summed probability over two orderings reduces order-dependent changes by 1.6--4.2~pp across all seven models and raises accuracy by up to 2.0~pp without lowering it for any model. When averaged over four orderings, Jev 1.13 reaches 82.5\% accuracy, exceeding Jev 1.14 with a single ordering (81.3\%).

\section{Discussion}

\subsection{Implications for production use}
Our findings have three practical implications for production pipelines such as routers, guardrails, and rerankers.

First, passing a standard order-blindness test does not guarantee that a model will give consistent answers when option order changes. In production pipelines, options are often placed in a fixed order (for example, placing the current draft first, or listing ``allow'' before ``block''). In such settings, a slot preference creates a systematic bias toward one specific action.

Second, whether model probabilities can be used for confidence-based routing depends on the specific model (Table~\ref{tab:gap}). If cases with a top-two probability gap below 0.6 are escalated to a stronger judge, fewer than 2\% of the remaining Jev decisions change under reordering. Under the same threshold, 16--18\% of decisions still change for OpenAI Decisions and Rune. Confidence thresholds must therefore be validated for each model and task~\cite{messoudi2026} rather than assumed to be reliable simply because probabilities are provided.

Third, mitigation can be chosen by cost rather than by adding prompt instructions. Anti-bias prompt sentences change neither the slot preference nor accuracy (Table~\ref{tab:official}); at no extra API cost, fixed option orders can instead be randomized per request, with the presented order logged for auditing. For models with reliable confidence gaps (such as Jev in Table~\ref{tab:gap}), only low-gap cases need a second ordering; otherwise, averaging probabilities across two or four orderings improves stability, and accuracy for most models (Table~\ref{tab:avg}), at two to four times the single-call cost.

\subsection{Limitations and future work}
Our pairwise slot and item-level analyses are exploratory; only the slot 2 minus slot 3 contrast for Jev was confirmed in a pre-registered follow-up run. In addition, our main dataset consists of four-candidate RewardBench 2 items with a single correct answer, supplemented by one two-candidate external dataset. We also did not evaluate a generative judge under the exact same experimental design. Finally, accuracy is measured against benchmark labels without checking for benchmark contamination. In future work, we plan to run pre-registered experiments with a generative-judge baseline, prompt ablations, tasks with more candidate options, and confidence-based selective multi-ordering.

\section{Conclusion}
A decision model can pass the standard primacy/recency test and still exhibit a strong slot preference. In our experiments, Jev 1.13 favored slot 2 over slot 3 by 5.5 percentage points, a pattern that is hidden when middle slots are averaged. Likewise, stable mean accuracy can hide unstable individual decisions, with roughly one in five items receiving a different selection under reordering. Practitioners should therefore report per-slot accuracy and item-level changes rather than relying solely on pooled tests, and average predictions across multiple orderings when the cost is acceptable. As a next step, these per-slot measurements could be used to automatically select or adjust option ordering for a given model and task.

\section*{Acknowledgment}
We thank Kerry Ivan Kurian (Endgame Labs, Inc.) for reviewing this paper.

\end{document}